\documentclass[conference]{IEEEtran}

\usepackage{amsmath,amssymb,amsfonts,mathtools}
\usepackage[utf8]{inputenc}
\usepackage[T1]{fontenc}
\usepackage[hidelinks]{hyperref}
\usepackage{url}
\usepackage{booktabs}
\usepackage{microtype}
\usepackage{xcolor}
\usepackage{graphicx}
\usepackage{multirow}
\usepackage{cite}
\usepackage{flushend}

\usepackage[capitalize,noabbrev]{cleveref}

\usepackage{caption}
\makeatletter
\def\input@path{{../}{./}}
\makeatother
\graphicspath{{../}}

\newif\ifanonymous
\ifdefined\anonymoussubmit\anonymoustrue\fi
\ifanonymous
  \newcommand{\paperauthors}{}%
  \newcommand{\byline}{\IEEEauthorblockN{Anonymous Authors}}%
\else
\newcommand{\paperauthors}{Haizhou Ge, Mengshuo Wang, Chen Wang, Lu Shi, Lei Han, Guyue Zhou, and Ruqi Huang}
\newcommand{\byline}{%
  \IEEEauthorblockN{Haizhou Ge\textsuperscript{1},
    Mengshuo Wang\textsuperscript{1},
    Chen Wang\textsuperscript{1,\ensuremath{\dagger}},
    Lu Shi\textsuperscript{1,\ensuremath{\dagger}},
    Lei Han\textsuperscript{2,\ensuremath{\dagger}},
    Guyue Zhou\textsuperscript{1,\ensuremath{\dagger}},
    Ruqi Huang\textsuperscript{1,\ensuremath{\dagger}}}%
  \IEEEauthorblockA{\textsuperscript{1}Tsinghua University\hspace{2em}\textsuperscript{2}DISCOVER Robotics}%
}
\newcommand{\bylinefootnote}{%
  \begingroup\renewcommand\thefootnote{}%
  \footnotetext{\hangindent=1em\hangafter=1\raggedright
    E-mail: \{ghz23, wangms25\}@mails.tsinghua.edu.cn, \{wangchen, zhouguyue\}@air.tsinghua.edu.cn, lus@nvidia.com, ruqihuang@sz.tsinghua.edu.cn, leo.han@discover-robotics.com.\newline
    \textsuperscript{\ensuremath{\dagger}}Corresponding authors.}%
  \addtocounter{footnote}{-1}\endgroup}
\fi
\hypersetup{pdftitle={Reading the Up Axis in the Gripper Plane: What Should a Vision-Language Model Report?}, pdfauthor={\paperauthors}}

\newcommand{\vx}{\mathbf{x}}
\newcommand{\vu}{\mathbf{u}}
\newcommand{\vo}{\mathbf{o}}
\newcommand{\vt}{\mathbf{t}}
\newcommand{\ez}{\mathbf{e}_z}
\newcommand{\xg}{\mathbf{x}_g}          
\newcommand{\yg}{\mathbf{y}_g}          
\newcommand{\zg}{\mathbf{z}_g}          
\newcommand{\mK}{K}                     
\newcommand{\mR}{R}                     
\newcommand{\mH}{H}                     
\newcommand{\Twg}{T_{wg}}
\newcommand{\Twc}{T_{wc}}

\title{Reading the Up Axis in the Gripper Plane:\\[2pt]
What Should a Vision-Language Model Report?}

\author{\byline}

\begin{document}
\bstctlcite{IEEEexample:BSTcontrol}

\newcommand{\nAxisVfour}{416}
\newcommand{\nObjVfour}{104}
\newcommand{\nFaceVfour}{20}
\newcommand{\nAxisStress}{76}
\newcommand{\nAxisNew}{368}
\newcommand{\nObjNew}{92}
\newcommand{\nPlaceableVfour}{268}
\newcommand{\nPlaceableNew}{273}
\newcommand{\nUprightVfour}{276}
\newcommand{\nUprightNew}{276}
\newcommand{\readOursVfour}{83}
\newcommand{\readOursNew}{80}
\newcommand{\readOursStress}{73}
\newcommand{\faceOursVfour}{14/20}
\newcommand{\dReadUntunedVfour}{+18.1 [+13.3, +23.1]}
\newcommand{\dReadUntunedNew}{+16.1 [+11.4, +20.9]}
\newcommand{\dReadNineVfour}{+9.9 [+5.5, +14.5]}
\newcommand{\dReadNineNew}{+9.5 [+5.1, +14.1]}
\newcommand{\dReadAstraVfour}{+3.8 [$-$0.6, +8.3]}
\newcommand{\dReadAstraNew}{+7.1 [+2.2, +11.9]}
\newcommand{\dReadGsVfour}{+6.7 [+1.6, +12.3]}
\newcommand{\dReadGsNew}{$-$0.6 [$-$6.6, +5.0]}
\newcommand{\dReadGmsVfour}{+21.7 [+16.9, +26.8]}
\newcommand{\dReadGmsNew}{+19.9 [+14.7, +25.1]}
\newcommand{\dReadGsStress}{+29.2 [+19.6, +38.8]}
\newcommand{\readCompactDinoVfour}{71}
\newcommand{\readCompactDinoNew}{66}
\newcommand{\readCompactResnetVfour}{60}
\newcommand{\readCompactResnetNew}{57}
\newcommand{\dReadCompactDinoVfour}{+12.4 [+7.0, +17.7]}
\newcommand{\dReadCompactDinoNew}{+14.2 [+8.7, +19.7]}
\newcommand{\dReadCompactDinoStress}{+9.6 [$-$0.0, +20.0]}
\newcommand{\dReadCompactResnetVfour}{+22.5 [+17.3, +27.6]}
\newcommand{\dReadCompactResnetNew}{+23.0 [+17.9, +28.2]}
\newcommand{\placeOpenVfour}{89}
\newcommand{\placeClosedVfour}{94}
\newcommand{\placeOpenNew}{85}
\newcommand{\placeClosedNew}{93}
\newcommand{\placeGsClosedVfour}{83}
\newcommand{\placeGsClosedNew}{86}
\newcommand{\dPlaceGsVfour}{+11.0 [+5.7, +16.7]}
\newcommand{\dPlaceGsNew}{+6.8 [+1.7, +11.9]}
\newcommand{\dPlaceGsOpenVfour}{+1.8 [$-$2.7, +6.5]}
\newcommand{\dPlaceGsOpenNew}{$-$2.3 [$-$8.9, +4.6]}
\newcommand{\dPlaceLoopVfour}{+4.7 [+1.6, +7.9]}
\newcommand{\dPlaceLoopNew}{+8.1 [+5.1, +11.5]}
\newcommand{\dPlaceLGVfour}{+7.7 [+3.4, +12.4]}
\newcommand{\dPlaceLGNew}{+13.7 [+8.6, +19.3]}
\newcommand{\dPlaceOwnGsVfour}{+37.5 [+29.8, +45.7]}
\newcommand{\dPlaceOwnGsNew}{+31.9 [+24.7, +39.2]}
\newcommand{\dPlaceOwnTrueVfour}{$-$14.1 [$-$18.2, $-$9.8]}
\newcommand{\dPlaceOwnTrueNew}{$-$17.6 [$-$22.4, $-$13.2]}
\newcommand{\dPlaceOAvTwoVfour}{+51.4 [+44.0, +58.9]}
\newcommand{\dPlaceAstraVfour}{+5.2 [+0.5, +10.4]}
\newcommand{\dPlaceAstraNew}{+8.5 [+3.2, +14.0]}
\newcommand{\dSecondWorldVfour}{+7.5 [+3.6, +11.5]}
\newcommand{\dSecondWorldNew}{+7.5 [+3.6, +11.5]}
\newcommand{\dSecondGripVfour}{+0.9 [$-$3.9, +5.1]}
\newcommand{\dSecondGripNew}{+2.6 [$-$3.0, +8.3]}
\newcommand{\dViewCropVfour}{$-$2.5 [$-$6.6, +2.0]}
\newcommand{\dViewCropStress}{$-$5.4 [$-$11.7, +0.8]}
\newcommand{\dHomographyStress}{+35.4 [+25.0, +45.4]}
\newcommand{\dThinkUntuned}{+2.6 [$-$1.5, +7.1]}
\newcommand{\dThinkTuned}{+1.0 [$-$1.8, +4.0]}
\newcommand{\secNoThinkUntuned}{2.15}
\newcommand{\secThinkUntuned}{6.38}
\newcommand{\nFormatModels}{7}
\newcommand{\nSecondVfour}{271}
\newcommand{\nSecondNew}{271}
\newcommand{\dSecondWGVfour}{+6.6 [+1.8, +11.1]}
\newcommand{\dSecondWGNew}{+5.0 [+0.8, +9.4]}
\newcommand{\dPlaceWGVfour}{+2.7 [$-$0.6, +5.9]}
\newcommand{\dPlaceWGNew}{+3.7 [+0.3, +7.3]}
\newcommand{\dPlaceKinOursGsVfour}{$-$2.1 [$-$6.4, +1.9]}
\newcommand{\dPlaceKinOursGsNew}{$-$3.3 [$-$7.6, +1.0]}
\newcommand{\dPlaceGsLoopVfour}{$-$4.6 [$-$9.4, $-$0.5]}
\newcommand{\dPlaceGsLoopNew}{$-$1.0 [$-$5.0, +3.1]}
\newcommand{\dPlaceLGLoopVfour}{+5.4 [+0.9, +9.9]}
\newcommand{\dPlaceLGLoopNew}{+4.9 [$-$0.6, +10.4]}
\newcommand{\placeLGProjOpenVfour}{87}
\newcommand{\placeLGProjOpenNew}{81}
\newcommand{\placeLGProjClosedVfour}{85.4}
\newcommand{\placeLGProjClosedNew}{79.7}
\newcommand{\dPlaceLGProjOpenVfour}{+2.1 [$-$2.7, +7.1]}
\newcommand{\dPlaceLGProjOpenNew}{+3.5 [$-$1.5, +8.7]}
\newcommand{\dPlaceLGProjClosedVfour}{+8.5 [+4.4, +13.4]}
\newcommand{\dPlaceLGProjClosedNew}{+13.3 [+8.2, +18.4]}
\newcommand{\dPlaceLGProjGainOpenVfour}{+6.3 [+3.2, +9.6]}
\newcommand{\dPlaceLGProjGainOpenNew}{+6.9 [+3.4, +10.5]}
\newcommand{\dPlaceLGProjGainClosedVfour}{$-$0.8 [$-$2.2, +0.0]}
\newcommand{\dPlaceLGProjGainClosedNew}{+0.4 [$-$1.7, +2.6]}
\newcommand{\oopLGClosedMedianVfour}{2.2}
\newcommand{\oopLGClosedMedianNew}{1.7}
\newcommand{\dReadGmsStress}{+20.0 [+10.0, +30.4]}
\newcommand{\readLGSixVfour}{81}
\newcommand{\readLGSixNew}{77}
\newcommand{\readOursSixVfour}{82}
\newcommand{\readOursSixNew}{79}
\newcommand{\dReadLGVfour}{+1.0 [$-$4.4, +6.3]}
\newcommand{\dReadLGNew}{+2.0 [$-$4.7, +9.0]}
\newcommand{\dThreeDLGVfour}{+16.3 [+9.6, +23.5]}
\newcommand{\dThreeDLGNew}{+13.8 [+6.5, +21.1]}
\newcommand{\threeDLGVfour}{65}
\newcommand{\threeDLGNew}{65}
\newcommand{\threeDGsVfour}{73}
\newcommand{\threeDGsNew}{77}
\newcommand{\oopTrueNinetyVfour}{1.3}
\newcommand{\oopTrueNinetyNew}{1.8}
\newcommand{\oopTrueMedianVfour}{0.1}
\newcommand{\oopTrueMedianNew}{0.1}
\newcommand{\oopLGMedianVfour}{6.8}
\newcommand{\oopLGMedianNew}{6.4}
\newcommand{\oopLGNinetyVfour}{22.7}
\newcommand{\oopLGNinetyNew}{32.0}
\newcommand{\nUprightReadVfour}{272}
\newcommand{\nUprightReadNew}{276}
\newcommand{\dPointAngleFtVfour}{$-$1.3 [$-$5.7, +3.2]}
\newcommand{\dPointAngleFtNew}{$-$2.0 [$-$6.9, +2.7]}
\newcommand{\dPointDialFtVfour}{+15.4 [+10.3, +20.5]}
\newcommand{\dPointDialFtNew}{+14.2 [+7.9, +19.9]}
\newcommand{\readAngleFtVfour}{84.2}
\newcommand{\readDialFtVfour}{67.5}
\newcommand{\readAngleFtNew}{81.9}
\newcommand{\readDialFtNew}{65.7}
\newcommand{\medErrOursVfour}{3.3}
\newcommand{\medErrOursNew}{3.6}
\newcommand{\medErrOursStress}{4.0}
\newcommand{\medErrGsVfour}{3.5}
\newcommand{\medErrGsNew}{2.9}
\newcommand{\medErrGsStress}{17.8}
\newcommand{\meanErrOursVfour}{10.7}
\newcommand{\meanErrOursNew}{12.8}
\newcommand{\meanErrOursStress}{15.2}
\newcommand{\meanErrGsVfour}{13.0}
\newcommand{\meanErrGsNew}{10.8}
\newcommand{\meanErrGsStress}{34.3}
\newcommand{\dReadGsVfourTen}{+5.0 [$-$1.0, +11.0]}
\newcommand{\dReadGsVfourThirty}{+4.1 [$-$1.0, +10.0]}
\newcommand{\dMeanErrGsVfour}{$-$2.3 [$-$5.2, +0.4]}
\newcommand{\dReadGmsStressThirty}{+8.3 [$-$2.5, +19.2]}
\newcommand{\dPointAngleMedian}{+24}
\newcommand{\dPointDialMedian}{+24}
\newcommand{\dPointGuidesMedian}{+21}
\newcommand{\dPointDevMedian}{+31}
\newcommand{\nFormatConclusive}{26}
\newcommand{\nFormatPairs}{28}
\newcommand{\dAngleDialFtVfour}{+16.7 [+10.9, +22.2]}
\newcommand{\dAngleDialFtNew}{+16.2 [+10.1, +21.6]}
\newcommand{\dPointAngleFtStress}{+2.1 [$-$7.5, +10.8]}
\newcommand{\dPointDialFtStress}{+17.1 [+7.5, +26.3]}
\newcommand{\dReadUntunedVfourPt}{18.1}
\newcommand{\dReadUntunedNewPt}{16.1}
\newcommand{\dReadNineVfourPt}{9.9}
\newcommand{\dReadNineNewPt}{9.5}
\newcommand{\dReadAstraVfourPt}{3.8}
\newcommand{\dReadAstraNewPt}{7.1}
\newcommand{\dReadGsVfourPt}{6.7}
\newcommand{\dReadGsNewPt}{0.6}
\newcommand{\dReadGmsVfourPt}{21.7}
\newcommand{\dReadGmsNewPt}{19.9}
\newcommand{\dReadGsStressPt}{29.2}
\newcommand{\dReadCompactDinoVfourPt}{12.4}
\newcommand{\dReadCompactDinoNewPt}{14.2}
\newcommand{\dReadCompactDinoStressPt}{9.6}
\newcommand{\dReadCompactResnetVfourPt}{22.5}
\newcommand{\dReadCompactResnetNewPt}{23.0}
\newcommand{\dPlaceGsVfourPt}{11.0}
\newcommand{\dPlaceGsNewPt}{6.8}
\newcommand{\dPlaceGsOpenVfourPt}{1.8}
\newcommand{\dPlaceGsOpenNewPt}{2.3}
\newcommand{\dPlaceLoopVfourPt}{4.7}
\newcommand{\dPlaceLoopNewPt}{8.1}
\newcommand{\dPlaceLGVfourPt}{7.7}
\newcommand{\dPlaceLGNewPt}{13.7}
\newcommand{\dPlaceOwnGsVfourPt}{37.5}
\newcommand{\dPlaceOwnGsNewPt}{31.9}
\newcommand{\dPlaceOwnTrueVfourPt}{14.1}
\newcommand{\dPlaceOwnTrueNewPt}{17.6}
\newcommand{\dPlaceOAvTwoVfourPt}{51.4}
\newcommand{\dPlaceAstraVfourPt}{5.2}
\newcommand{\dPlaceAstraNewPt}{8.5}
\newcommand{\dSecondWorldVfourPt}{7.5}
\newcommand{\dSecondWorldNewPt}{7.5}
\newcommand{\dSecondGripVfourPt}{0.9}
\newcommand{\dSecondGripNewPt}{2.6}
\newcommand{\dViewCropVfourPt}{2.5}
\newcommand{\dViewCropStressPt}{5.4}
\newcommand{\dHomographyStressPt}{35.4}
\newcommand{\dThinkUntunedPt}{2.6}
\newcommand{\dThinkTunedPt}{1.0}
\newcommand{\dSecondWGVfourPt}{6.6}
\newcommand{\dSecondWGNewPt}{5.0}
\newcommand{\dPlaceWGVfourPt}{2.7}
\newcommand{\dPlaceWGNewPt}{3.7}
\newcommand{\dPlaceKinOursGsVfourPt}{2.1}
\newcommand{\dPlaceKinOursGsNewPt}{3.3}
\newcommand{\dPlaceGsLoopVfourPt}{4.6}
\newcommand{\dPlaceGsLoopNewPt}{1.0}
\newcommand{\dPlaceLGLoopVfourPt}{5.4}
\newcommand{\dPlaceLGLoopNewPt}{4.9}
\newcommand{\dPlaceLGProjOpenVfourPt}{2.1}
\newcommand{\dPlaceLGProjOpenNewPt}{3.5}
\newcommand{\dPlaceLGProjClosedVfourPt}{8.5}
\newcommand{\dPlaceLGProjClosedNewPt}{13.3}
\newcommand{\dPlaceLGProjGainOpenVfourPt}{6.3}
\newcommand{\dPlaceLGProjGainOpenNewPt}{6.9}
\newcommand{\dPlaceLGProjGainClosedVfourPt}{0.8}
\newcommand{\dPlaceLGProjGainClosedNewPt}{0.4}
\newcommand{\dReadGmsStressPt}{20.0}
\newcommand{\dReadLGVfourPt}{1.0}
\newcommand{\dReadLGNewPt}{2.0}
\newcommand{\dThreeDLGVfourPt}{16.3}
\newcommand{\dThreeDLGNewPt}{13.8}
\newcommand{\dPointAngleFtVfourPt}{1.3}
\newcommand{\dPointAngleFtNewPt}{2.0}
\newcommand{\dPointDialFtVfourPt}{15.4}
\newcommand{\dPointDialFtNewPt}{14.2}
\newcommand{\dReadGsVfourTenPt}{5.0}
\newcommand{\dReadGsVfourThirtyPt}{4.1}
\newcommand{\dMeanErrGsVfourPt}{2.3}
\newcommand{\dReadGmsStressThirtyPt}{8.3}
\newcommand{\dAngleDialFtVfourPt}{16.7}
\newcommand{\dAngleDialFtNewPt}{16.2}
\newcommand{\dPointAngleFtStressPt}{2.1}
\newcommand{\dPointDialFtStressPt}{17.1}

\maketitle

\ifanonymous\else\bylinefootnote\fi

\begin{abstract}
A robot setting a grasped object down upright needs its up axis. When the object's symmetry plane lies near the plane
midway between the finger pads, kinematics locate this gripper plane, and in a view of it the up axis is a line whose
angle gives the rotation to upright. We ask how a vision-language model (VLM) should report that line: pointing at its
two ends, or stating an angle, an angle against drawn guides, a left or right deviation, or the letter of one of
several drawn candidate lines. Across seven untuned open VLMs, pointing reads the axis within 15 degrees a median of
21 to 31 points more often than any other format. After fine-tuning Qwen3.8-27B in three formats, pointing and stating
the angle differ inconclusively and both lead the lettered lines by 14 to 17 points. Fine-tuned to point, this model
reads 80 to 83\% of nearly 800 simulated grasp states in eight shape classes, and, told which end is up, places 93 to
94\% of the six upright classes' states that the true axis places upright, after a second, corrective reading. Mask geometry comes
close only with each object's shape priors, two small models trained on the same data read at least 12 points fewer,
and a reconstruction reader, its axis projected onto the plane, places 8.5 to 13.3 points fewer after the second
reading.

\end{abstract}


\section{Introduction}
\label{sec:intro}

\begin{figure*}[t]
  \centering
  \includegraphics[width=\textwidth]{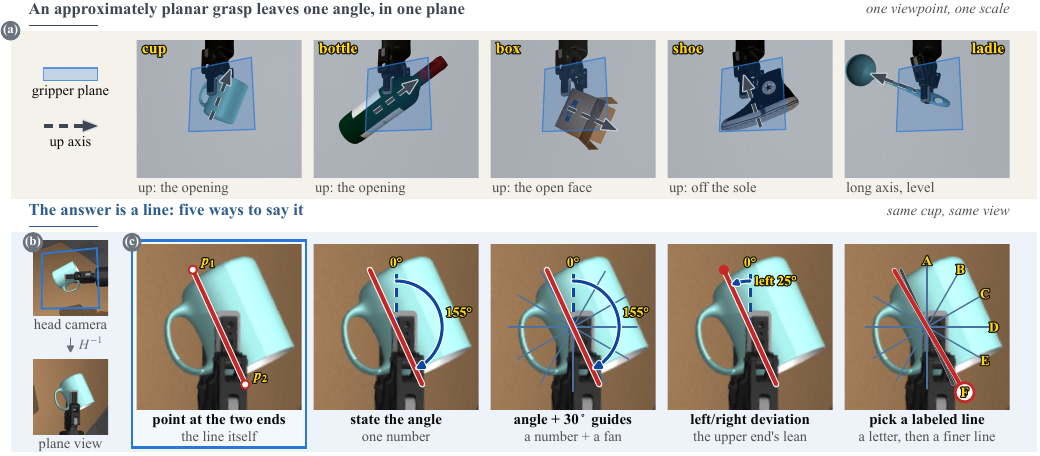}
  \caption{Reading a grasped object's up axis in the gripper plane. (a)~Five classes whose up axis means different
  things, each named in its picture; under an approximately planar grasp the axis (dashed, its arrow at the up end)
  lies in the gripper plane (blue). (b)~The head camera
  sees the plane askew; mapping its image into the plane with the inverse plane homography $\mH^{-1}$ gives the
  gripper-plane view, where the rotation is one line, one angle $\phi$. (c)~The same cup and line in the five answer
  formats compared: the two
  ends pointed at (framed: the format of the main results, which reads best untuned), the angle, the angle with $30^\circ$ guides, a left/right
  deviation, and a labeled line, picked among six and then refined among lines $5^\circ$ apart. In all but the last
  the answer (red) lies on the true axis (gray); the last shows its first pick, among six lines ($150^\circ$ for the
  true $155^\circ$).}
  \label{fig:hero}
\vspace{-4pt}
\end{figure*}

A robot that tidies a table or puts groceries away picks an object up wherever a stable grasp is found, and then has to
set it down upright: a bottle on its base, a mug with its opening up. A stable grasp need not determine the object's
orientation in the hand: the object can pivot about the closing axis~\cite{toskov2022inhand,waltersson2024perception}.
To set the object down upright, the robot must know where the object's up axis points after the grasp.

Three routes exist, each with its own cost. One is to reconstruct the grasped object and judge the reconstruction:
Lan-grasp~\cite{mirjalili2023langrasp} (v3) reconstructs it from one view with SAM~3D~\cite{sam3d2025}, renders six
candidates along the reconstruction's axes and lets a vision-language model (VLM) pick the upright one; its accuracy is bounded by the single-view reconstruction, which degrades when the camera is not where the reconstruction model expects it~\cite{zhan2026camerarotation}.
A second is to estimate the pose or a placement from depth or an object model, or to train on the object
category~\cite{newbury2020learning,noh2023learning,wen2023foundationpose}, which can require object models or
category-specific training.
A third is to read the axis in the image, either from the principal axis of a
segmentation mask, which needs to know, per object, whether the up axis is the long one, or from a VLM, which states
rotation angles poorly without tuning~\cite{wang2026rotated,niu2025rotbench,gopinath2026why}. Whether that limit lies
in the model or in the answer it is asked to give has not been tested on grasped objects.\looseness=-1

We start from what the grasp provides. Two flat finger pads press the object between them, and under an
\emph{approximately planar grasp}, in which the object's symmetry plane lies near the plane between the fingers, the
rotation in the grasp reduces to a single angle; flat pads constrain a grasped object's pose uncertainty to a plane
in this way~\cite{nagahama2025bimanual}. The robot's kinematics give this \emph{gripper plane}, and mapping the head
camera's image onto it gives a view in which the up axis is a line (\cref{fig:hero}a,b). Any method that gives this
line---we call it a \emph{reader}---feeds the same placement procedure: read the line, rotate the end effector by
the residual angle, place. A VLM can give the line itself, by pointing at its two ends, or paraphrase it as an angle,
a deviation or a letter (\cref{fig:hero}c); the view and the instance are the same, so the formats can be compared
directly, and other readers serve as controls (\cref{sec:readers}). Our contributions are:\looseness=-1
\begin{itemize}
  \item \textbf{A comparison of answer formats for a VLM reading the axis in the gripper plane.} Untuned, pointing at
  the line's two ends reads the axis best in each of seven open VLMs; after the same fine-tuning, pointing and stating
  the angle differ inconclusively, and both lead picking a labeled line.
  \item \textbf{A benchmark for placing grasped objects upright.} Grasp states of about 200 objects in eight shape classes,
  in two object sets and a set at steeper camera tilts, with exact ground truth and a placement procedure.
  \item \textbf{A pointing reader that suffices for placement, against controls.} Fine-tuned on simulated grasps,
  it reads 80 to 83\% of the test states within $15^\circ$ and, told which end is up, places 93 to 94\% of the states
  the true axis places upright after one corrective reading; mask geometry comes close only with per-object shape
  priors, and the other controls trail it.
\end{itemize}
\looseness=0 

\section{Related Work}
\label{sec:related}

\textbf{Reorienting and placing grasped objects.} Learned reorientation methods plan intermediate poses or regrasps from
depth and object reconstructions~\cite{wada2022reorientbot,mishra2023reorientdiff,xu2022learning}, and placement
networks predict an upright rotation or a stable support face from the grasped object's point cloud or
image~\cite{newbury2020learning,noh2023learning}. Model-based pose trackers recover the pose given a mesh or
reference views~\cite{wen2023foundationpose}, and recent systems reconstruct objects with 3D foundation models
before choosing a goal pose~\cite{zhi2024graspedgeometry,li2026explicitworldmodel}. Lan-grasp~\cite{mirjalili2023langrasp}
is the closest prior system: after the grasp it reconstructs the object with SAM~3D, renders six axis-aligned candidates
and lets a VLM pick the upright one. Tactile work measures the rotation in the grasp while the object
pivots~\cite{toskov2022inhand,waltersson2024perception}; we read the axis visually instead, in the plane the grasp
provides, with no reconstruction, depth map or object model for the reading, and keep reconstruction as a control.

\textbf{VLMs for orientation and spatial constraints in manipulation.} Keypoint and axis constraints express
manipulation goals a solver turns into poses~\cite{manuelli2019kpam}; VLMs now propose constraints on
keypoints or parts~\cite{huang2024rekep,huang2024copa,pan2025omnimanip}, predict language-described directions on
point clouds~\cite{qi2025sofar}, or refine a 6D pose against renders~\cite{baik2026textguided}. Visual
prompting asks a VLM to choose among marks, arrows or sampled actions on the image~\cite{yang2023setofmark,nasiriany2024pivot,liu2024moka,guo2025pursuing},
and pointing models answer with image coordinates~\cite{deitke2024molmo,yuan2024robopoint,clark2026molmopoint}.
Concurrent work writes the stereo calibration into the prompt so a VLM reads metric depth~\cite{yan2026stereovlm},
much as we map the image into the gripper plane. These methods act on objects at rest;
here the kinematics reduce a held object's orientation to an angle in one plane, and we compare pointing at the
line's two ends with stating that angle, with a left/right deviation and with choosing among labeled lines drawn on the view.

\textbf{Diagnosing orientation in VLMs.} Benchmarks find that VLMs detect a rotation but misjudge its size and collapse
exact angles onto multiples of $90^\circ$~\cite{wang2026rotated,niu2025rotbench}, that orientation reasoning breaks down
across perspective and reference frames~\cite{tasnim2025seeing}, that the orientation is present in the vision encoder
but not used by the language output~\cite{gopinath2026why}, and that clock reading improves with fine-tuning partly by
memorizing the training distribution~\cite{fu2025have}, which leaves open how much of the gain survives new objects.
Embodied benchmarks test orientation alongside placement and
affordance tasks~\cite{zhao2026espire,zhang2026embodied3dbench}, and Orient Anything~V2 is a dedicated orientation
model~\cite{wang2026orient}. Our test sets hold objects in a gripper, with finger occlusion, controlled grasp
geometry and exact ground truth, and we end in placement on held-out objects.

\section{Reading in the Gripper Plane}
\label{sec:method}

\subsection{Problem Setup}
\label{sec:problem}

A two-finger gripper holds an object; the head camera's intrinsics $\mK$, its pose $\Twc$ and the gripper pose $\Twg$
are known from calibration and kinematics. In the gripper frame, $\yg$ is the closing axis, along which the
fingers close, $\zg$ the approach direction, from the wrist toward the fingertips, and $\xg = \yg \times \zg$ completes a
right-handed frame. The object's \emph{up axis} $\vu$ is the axis that should be vertical once the
object is set down: a bottle's or a mug's axis through its opening, the normal of a flat object's large face, the
normal to the plane defined by a dish's rim and, for a box, the edge that is usually vertical when its upright is
visible (any edge for a featureless cube). Tools are the one exception to the name: they are laid flat, so their up
axis is the long axis, which should end up horizontal.
The up axis is a line; which of its two ends is up, the \emph{up end}, is a separate quantity. The goal is $\vu$
in the gripper frame, from which the end-effector rotation that sets the object upright follows.

\emph{(i) Approximately planar grasp.} The object is held so that a symmetry plane containing its up axis lies near
the gripper plane, the plane midway between the finger pads, spanned by $\xg$ and $\zg$ with normal $\yg$. The
uncertainty left by the grasp is then mainly the rotation $\phi$ about $\yg$, and $\vu$ is a line in the gripper plane.
Dishes, held by the rim, are the exception: their up axis lies in the plane spanned by $\yg$ and $\zg$, and they are
read in that plane, with $\yg$ in place of $\xg$ below. In the six upright classes (all but dishes and tools) the true
up axis lies within \oopTrueNinetyVfour$^\circ$ and \oopTrueNinetyNew$^\circ$ (90th percentile) of the gripper plane on the
main and category sets (\cref{sec:setup}),
and when an object starts $20^\circ$ out of the plane, closing the fingers presses it back to a median of $4^\circ$
(boxes $15^\circ$).

\emph{(ii) The up end.} A reading gives a line. Its up end is either judged by the reader (for the fine-tuned VLMs, the order of
the two points) or given externally, for instance judged from a view of the object before the grasp or by a
kinematic rule such as taking the end toward the arm as up (\cref{sec:placement}); an external hint need only point within
$90^\circ$ of the up end, which picks one of the line's two directions. The main results take it from the test sets'
ground truth, and \cref{sec:placement} reports placement when the VLM judges it.

\subsection{Gripper-Plane View}
\label{sec:view}

A point with coordinates $(a, b)$ in the gripper plane is, in the world, $\vx = \vo + a\,\xg + b\,\zg$, where
$\vo$ is the point midway between the finger pads (TCP) and $\xg$, $\zg$ the gripper axes. With $(\mR, \vt)$ the
world-to-camera transform from $\Twc$, its head-camera pixel is
\begin{equation}
  \tilde{\mathbf{p}} \propto \mK(\mR\vx + \vt) = \underbrace{\mK\,[\,\mR\xg \;\; \mR\zg \;\; \mR\vo + \vt\,]}_{\mH}\,(a, b, 1)^\top,
  \label{eq:homography}
\end{equation}
the homography $\mH$ induced by the plane~\cite{hartley2004multiple}. Sampling the head-camera image at
$\mH(a, b, 1)^\top$ on a grid of $(a, b)$ gives the \emph{gripper-plane view} (\cref{fig:hero}b), centred on the gripper, with image up
along $\zg$ and a fixed metric scale. How strongly the head camera foreshortens the plane is set by the \emph{view
tilt}, the angle between its line of sight and the plane's normal ($0^\circ$ sees the plane face-on). A line in this view with direction $(\Delta a, \Delta b)$ gives the angle
$\phi = \operatorname{atan2}(\Delta a, \Delta b)$ from $\zg$ and the up axis $\vu = \sin\phi\,\xg + \cos\phi\,\zg$.
The view defines the frame of the reading: every answer is scored in it, and a reader that answers on the original
head-camera image, such as the crop model of \cref{sec:scope}, needs $\mH^{-1}$ to map its answer into the plane
before the angle is taken. An error in the
camera's position alone maps the plane by a similarity, which keeps angles; a $2^\circ$ error in its rotation, about
random axes, adds a median of $1.1^\circ$ to a perfect reading (90th percentile $1.95^\circ$).\looseness=-1

\subsection{Answer Formats}
\label{sec:answer}

A VLM reader receives the gripper-plane view and a prompt that names the object, defines its up axis and asks for the
axis's direction in the view; the formats differ in how the answer is asked for (\cref{fig:hero}c), and any of them
may instead answer that the axis points at the camera. \emph{Pointing} asks for the two ends $(p_1, p_2)$ of the axis in
coordinates from 0 to 1000 on the view, in either order, and the angle is that of the direction $p_2 - p_1$; for tools,
$p_1$ is the handle end and $p_2$ the working end. The fine-tuned models are trained to give the bottom first, so their
point order names the up end, and the two points map to gripper coordinates directly. \emph{Stating the angle} asks
for the line's direction, clockwise from image up, $0$--$179^\circ$; \emph{with guides}, six lines $30^\circ$ apart,
labeled with their angles, are drawn through the view's centre. \emph{A left/right deviation} asks whether the line's
upper end leans left or right and by how much from vertical ($0$--$90^\circ$). \emph{Picking a labeled line} draws six
lines $30^\circ$ apart, marked A--F, and asks for the nearest; a second prompt, on the view turned to that line, picks
the nearest of seven lines $5^\circ$ apart. The guide and labeled-line formats draw lines on the view itself; the
other two ask only a question. These four ask only for the line, the quantity the metric
scores (\cref{sec:setup}), so that the formats are compared on the axis alone; any of them could also ask for the up end, for instance as an angle
over $0$--$359^\circ$, which we do not test.
The prompts of the main results state the box and dish rules in two extra lines; the format comparison uses the
prompt without them.

\subsection{Control Readers}
\label{sec:readers}

The controls read the same view unless stated otherwise.

\textbf{Mask geometry.} SAM~3~\cite{carion2025sam3}, prompted with the object's name, segments the object; the gripper's
pixels, known from the kinematics, are removed, and the reader selects one of the mask's two principal axes. Gs chooses
the long or the short one from each test object's own shape class and elongation, and for boxes
takes an edge of the minimum-area rectangle instead; these per-object priors are privileged. Gms uses the same mask without priors and
always returns the long axis. G applies Gs's rule to the true mask and serves only as a reference. Geometry cannot
answer that the axis points at the camera and cannot tell the two ends apart.

\textbf{Orientation model.} Orient Anything~V2~\cite{wang2026orient} receives the view with the object cut out by the
SAM~3 mask and predicts the object's canonical up; for a long tool that is the large face's normal, not the long axis
asked for, so it gives no answer for tools.

\textbf{Compact models.} Two models are trained on exactly the fine-tuned 27B's examples to give the same answer, two
points and which of them is up: a frozen DINOv2-B encoder~\cite{oquab2024dinov2} with a small head, and an ImageNet
ResNet-50~\cite{he2016resnet} fine-tuned end to end.\looseness=-1

\textbf{Reconstruction reader.} It reimplements the reconstruct-and-select step of Lan-grasp~\cite{mirjalili2023langrasp},
which reconstructs with SAM~3D~\cite{sam3d2025}, as the selection prompt is not published: from the head-camera image
and the SAM~3 mask it reconstructs the object and its pose, renders six candidates along the reconstruction's axes and
lets a VLM pick the
upright one; the chosen orientation is applied, and the hand then turns $90^\circ$ about world up for the corrective
reading. We used the fine-tuned 27B's untuned base as the selecting VLM in place of Lan-grasp's ChatGPT~4.5, so that
selector and reader share a base model. For the reading comparison, its chosen 3D axis is projected onto the
gripper-plane view.

\subsection{Fine-Tuning the VLM Readers}
\label{sec:finetune}

The VLM readers are fine-tuned on 2{,}505 grasp states of a pool of 283 training objects, none of which appears in
any test set; every tenth object by ID is held out for validation (288 states). The training targets are the projected ends of the true up axis in the view. We train
rank-32 LoRA adapters~\cite{hu2022lora} on the language model's projections, leaving the vision tower frozen, for one
epoch. To compare formats after training, the 27B is also fine-tuned once to state the angle and once to pick a
labeled line, on the same states, targets and settings.

\subsection{Placement Procedure and the Corrective Reading}
\label{sec:procedure}

Given the first reading and its up end, the robot applies the smallest rotation that aligns $\vu$ with world up
$\ez$~\cite{wahba1965least} (or makes $\vu$ horizontal for tools). It reads again before placement only if the first
reading gives a line and the rotation exceeds $15^\circ$.
For this second look, the robot adjusts the gripper height within its limits to bring the camera's downward
angle as close as possible to the first view tilt. Turning the gripper about $\ez$ improves the view without changing the object's
inclination. The robot chooses the smallest turn that brings either side of the gripper plane within $30^\circ$
of a face-on view. If the camera looks down by more than $30^\circ$, no turn about $\ez$ can meet this bound.
The robot then turns just enough to minimize view tilt. On the main set, the maximum view tilt after the turn
is $44.7^\circ$ and the median extra turn is $22^\circ$.
The turn never exceeds $90^\circ$, the fixed turn for the reconstruction reader (\cref{sec:reconstruction}).

We rotate the second rectified image so that image up is world up. In this \emph{world-aligned view}, the axis
should now appear vertical (horizontal for tools). Any deviation shows how far and which way to correct the pose.
The control, the \emph{gripper-aligned repeat}, uses the same motions and camera image but aligns image up with
$\zg$. If the second reading gives a line, the robot uses it to correct the pose before placement. Otherwise it
relies on the first reading.

\section{Test Sets and Setup}
\label{sec:setup}

\textbf{Grasp states.} All simulations run in MuJoCo~\cite{todorov2012mujoco}: a floating Robotiq 2F-85
gripper, a head
camera 1.50~m above the floor and 0.29~m in front of the table's near edge, and objects from CanoVerse~\cite{jin2026canoverse}, whose
meshes come in a canonical orientation; we keep single objects, not scenes or sets, that stand upright in that frame,
and for tools only those whose working end can be told. Each object is \emph{configured}, that is, given a size, a mass and a grasp
(closing axis and grasp point; held by the body, the rim or the handle). Each grasp state is made by sampling the
rotation in the grasp and the hand's pose in front of the head, closing the fingers and letting the object settle under
gravity; the ground truth is the settled pose, so any slip is included. In eight shape classes the up axis appears as a line in
the view: bottle, can or cylinder, cup or open container, box, irregular figure, dish, handled container and tool. Flat
objects held across their thickness face the camera and are counted separately.

\textbf{Test sets.} The \emph{main set} has 109 objects, each given its own size, mass and grasp, and 436 grasp states at view tilt
$10$--$45^\circ$: \nAxisVfour{} states of \nObjVfour{} objects in the eight classes, and \nFaceVfour{} states whose up
axis points at the camera. The \emph{steep-view set} has 80 further grasp states of 20 main-set objects, four in each of
five classes (bottle, can or cylinder, cup or open container, box, irregular figure), sampled separately, at view tilt
$45$--$70^\circ$; 76 states of 19 objects are scored (one object's four states point at the camera). The \emph{category set} has \nObjNew{} other objects,
given per-category sizes, masses and grasps as the training objects were, with \nAxisNew{} states at view tilt
$10$--$45^\circ$. The main and category sets are pooled only in \cref{fig:scope}b.

\textbf{Metric.} The axis error is the angle between the read and the true up axis, both as lines, so which end is up
is not scored ($0$--$90^\circ$). A state is \emph{read} if its axis error is at most $15^\circ$, the same tolerance as
for placement; reading accuracy is the share of states read, averaged over the shape classes with every class weighted
equally. Differences are
paired, with 95\% confidence intervals (CIs) from bootstrap draws that resample objects within each class, since the
states of one object are correlated (2000 draws, one fixed seed); in the text a pair of numbers gives the main set, then
the category set, and a difference is pointing minus the other format, or the fine-tuned 27B minus the other reader, unless stated otherwise. When a CI contains 0 we call the difference inconclusive.

\textbf{Models.} The VLM readers are ten untuned models (nine open models from 8B to 31B, and gpt-6-astra) and two
fine-tuned on grasps of training objects (Qwen3.5-9B and Qwen3.8-27B); the open models include
Gemma~4~\cite{gemma2026gemma4}, RoboBrain~2.5~\cite{tan2026robobrain} and RynnBrain~\cite{dang2026rynnbrain}. The answer
formats are compared on seven of the open models and on the fine-tuned 27B. Each model answers on one image per view;
unless stated otherwise, the open models run with thinking mode off and temperature 0 and are served with
vLLM~\cite{kwon2023vllm}, and
gpt-6-astra is queried at medium reasoning effort.

\textbf{Placement.} Once the object has turned to the target orientation, hand and object move to $4$~cm above a
table, are held
for $0.3$~s and lowered at $3$~cm/s until the object first touches the table; the gripper does not collide with the
table, and the object stays fixed in the hand until contact, so failures come from the reading and from what happens
after contact. The gripper then opens and withdraws, and the object rests for $2$~s. A placement succeeds if
the up axis stays within $15^\circ$ of vertical during the last second (tools: of horizontal) and was within $45^\circ$
of it when the object first touched the table. The main placement metric uses the \emph{placeable states}, those the
true up axis places upright: \nPlaceableVfour{} of \nUprightVfour{} and \nPlaceableNew{} of \nUprightNew{} states of the
six upright classes (all but dishes and tools) on the main and category sets. The others fail this placement;
\cref{tab:placement} also reports all states.

\section{Experiments}
\label{sec:experiments}


\subsection{What the VLM Should Report}
\label{sec:formats}

\begin{table}[t]
\centering
\caption{What the VLM reports: share of states read within $15^\circ$ when pointing at the line's two ends (Point, \%, class-balanced), and pointing minus each other format on the same states (points). Angle: the direction, $0$--$179^\circ$; Guides: the same, with labeled lines $30^\circ$ apart drawn; Dev.: the upper end's lean left or right and its size; Line: the nearest of six labeled lines, then of seven $5^\circ$ apart. Untuned: main set; the prompt omits the box and dish rules of Sec.~\ref{sec:answer}, and Qwen3.8-27B is quantized to FP8, so Point differs from Table~\ref{tab:reading}. Fine-tuned: the 27B fine-tuned in each format on the same states. Parentheses: the 95\% CI (objects resampled within classes) contains 0. Main, Steep, Category: Sec.~\ref{sec:setup}.}
\label{tab:formats}
\footnotesize
\setlength{\tabcolsep}{3.4pt}
\begin{tabular}{ll c cccc}
\toprule
 & & & \multicolumn{4}{c}{Point $-$ each other format} \\
\cmidrule(lr){4-7}
 & & Point & Angle & Guides & Dev. & Line \\
\midrule
\multirow{8}{*}{Untuned} & Qwen3.8-27B & 62 & +24 & +19 & +20 & +24 \\
 & Qwen3.5-9B & 49 & +24 & +22 & +31 & +32 \\
 & Qwen3-VL-8B & 47 & +25 & +26 & +19 & +34 \\
 & SpatialAxiom-9B & 55 & +22 & +19 & +31 & +24 \\
 & RoboBrain2.5-8B & 50 & +30 & +29 & +34 & +30 \\
 & RynnBrain-9B & 50 & +8 & +21 & +33 & +21 \\
 & SenseNova-SI-8B & 19 & +10 & (+4) & +7 & (+3) \\
 & Median & & +24 & +21 & +31 & +24 \\
\midrule
\multirow{3}{*}{Fine-tuned 27B} & Main & 83 & ($-$1) & -- & -- & +15 \\
 & Steep & 73 & (+2) & -- & -- & +17 \\
 & Category & 80 & ($-$2) & -- & -- & +14 \\
\bottomrule
\end{tabular}
\end{table}

\begin{table*}[t]
\centering
\caption{Reading accuracy (\% of states with axis error $\le 15^\circ$, ignoring which end is up; Sec.~\ref{sec:setup}) of the pointing VLMs and the control readers (Secs.~\ref{sec:answer} and~\ref{sec:readers}); a state left unanswered counts as an error. $^{\ast}$The object's shape class and elongation are given. Other open VLMs: lowest and highest of the seven. Cyl.: can or cylinder; Cont.: cup or open container; Irreg.: irregular figure; Handled: handled container. The reconstruction reader was evaluated only on the six upright classes (main and category sets), so it has no mean over all classes; Sec.~\ref{sec:reconstruction} compares it on those six. Bold: the column's maximum, G excluded; --: not evaluated or not listed.}
\label{tab:reading}
\footnotesize
\setlength{\tabcolsep}{3.75pt}
\begin{tabular}{ll ccc cccccccc}
\toprule
 & & \multicolumn{3}{c}{Mean over classes} & \multicolumn{8}{c}{Main set by class} \\
\cmidrule(lr){3-5}\cmidrule(lr){6-13}
 & System & Main & Steep & Category & Bottle & Cyl. & Cont. & Box & Irreg. & Dish & Handled & Tool \\
\midrule
\multirow{6}{*}{VLM} & Qwen3.8-27B, fine-tuned & \textbf{83} & \textbf{73} & 80 & \textbf{100} & \textbf{100} & 82 & 65 & 68 & 73 & \textbf{75} & \textbf{100} \\
 & Qwen3.5-9B, fine-tuned & 73 & 62 & 70 & 98 & \textbf{100} & 73 & 43 & 64 & 40 & 67 & \textbf{100} \\
\addlinespace[2.5pt]
 & gpt-6-astra & 79 & 67 & 73 & 94 & 98 & 80 & 65 & \textbf{75} & 58 & 64 & 99 \\
 & Qwen3.8-27B, untuned & 65 & 58 & 64 & 98 & 98 & 78 & 35 & 41 & 35 & 33 & \textbf{100} \\
 & Qwen3.5-9B, untuned & 51 & 43 & 51 & 85 & 83 & 50 & 35 & 34 & 17 & 8 & 99 \\
 & Other open VLMs (7) & 16--63 & 18--62 & -- & -- & -- & -- & -- & -- & -- & -- & -- \\
\midrule
\multirow{2}{*}{Compact models} & Frozen DINOv2-B, MLP head & 71 & 63 & 66 & 94 & 95 & 70 & 38 & 57 & \textbf{83} & 33 & 94 \\
 & ResNet-50, fine-tuned & 60 & 48 & 57 & \textbf{100} & 93 & 52 & 23 & 45 & 57 & 36 & 79 \\
\midrule
\multirow{3}{*}{Geometry} & Gs: SAM 3 mask, shape priors$^{\ast}$ & 76 & 43 & \textbf{81} & 94 & 93 & 57 & \textbf{78} & 64 & 72 & 56 & 98 \\
 & Gms: SAM 3 mask, no priors & 61 & 53 & 60 & 94 & 93 & 67 & 40 & 59 & 3 & 36 & 98 \\
 & G: true mask, shape priors$^{\ast}$ & 80 & 50 & 85 & 94 & 95 & 60 & 95 & 66 & 72 & 56 & 100 \\
\midrule
\multirow{1}{*}{Orientation model} & Orient Anything V2 (no tool output) & 23 & -- & -- & 42 & 13 & 20 & 48 & 20 & 23 & 19 & 0 \\
\midrule
\multirow{1}{*}{Reconstruction} & SAM 3D, axis projected onto the view & -- & -- & -- & 94 & 95 & \textbf{92} & 60 & 68 & -- & \textbf{75} & -- \\
\bottomrule
\end{tabular}
\vspace{1pt}
\end{table*}

In each of the seven untuned open VLMs, pointing reads the axis best (\cref{tab:formats}): it leads every other format,
conclusively in \nFormatConclusive{} of the \nFormatPairs{} comparisons, by a median of 21 to 31 points depending on the
format.

After the same fine-tuning, pointing and stating the angle differ inconclusively on all three sets, whereas both lead
the labeled line conclusively, by 14 to 17 points.
Training thus leaves no measurable cost to turning the line\nopagebreak{} into a number, but one to picking it from labeled lines.
The claim that pointing beats stating the angle is therefore limited to untuned models,
and pointing is kept for what the other formats, as asked here, lack: the order of its points gives the up end (\cref{sec:placement}),
and the two points map to gripper coordinates directly.

Fine-tuning raises the pointing 27B's reading conclusively on the main and category sets and puts it conclusively above
the fine-tuned 9B, a model differing in both size and generation (\cref{tab:reading}). On the main set, thinking mode
(reasoning before answering) triples the untuned 27B's median time per answer without a clear gain; the fine-tuned 27B
then puts every answer inside its reasoning, and read from there it shows no clear gain either.

Read one way, the spread suggests the models do not understand the image so much as perform a familiar visual task,
pointing at things in it. Were the axis understood, the answer should change little with the way it is asked for;
instead the same weights lose 21 to 34 points when the axis must be worded rather than pointed at, losing in the same
order in all seven models, and a larger untuned model does no better (\cref{sec:reading}). Fine-tuning shows the
ability can be elicited: after training, the angle reads as well as pointing, inconclusive on all three sets. It does
not carry further: the labeled line stays 14 to 17 points behind, and on plates held at an angle the fine-tuned 27B
reads only a few of the states and misjudges the lean as the untuned model does.

\subsection{Is a VLM Needed?}
\label{sec:reading}

\Cref{tab:reading} sets the fine-tuned pointing 27B against control readers, each answering one question about the
need for a VLM.

\emph{Is the up axis not the mask's principal axis?} Without priors, mask geometry (Gms) trails by about 20 points.
Given each object's shape class and elongation, Gs comes close: the 27B leads it conclusively on the main set, but
the two differ inconclusively on the category set. At class level on the main set, Gs reads boxes a little better,
helped by their rectangle edges, while the 27B leads on cups and handled containers, where the rule more often picks
the wrong axis even on the true mask (G). Geometry thus comes close only with per-object priors the VLM does not receive, and it
gives no up end. In steep views Gs falls below even Gms: mapping the image into the plane stretches the parts that
stand out of it, and the elongation prior picks the~wrong~axis.\looseness=1

\emph{Does an orientation model not suffice?} Orient Anything~V2 gives no answer for tools, whose long axis its
output does not contain (\cref{sec:readers}). In every other class it reads fewer than half of the states: it does not
carry over to a held, partly occluded object.

\emph{Is it the training data rather than the VLM?} Compact models trained on exactly the 27B's examples to give the
same two points trail it, the better of them by \dReadCompactDinoVfourPt{} and \dReadCompactDinoNewPt{} points, so
neither the training set nor the answer format alone explains the reading.

\emph{Would a stronger untuned VLM do?} gpt-6-astra, evaluated once on each set, comes closest of the untuned VLMs; the
fine-tuned 27B reads more on both sets, conclusively only on the category set. On the main set none of the seven other
open VLMs, among
them the larger Qwen3.8-Flash-Next and Gemma~4, exceeds even the untuned 27B.

Rescoring the reader comparisons at $10^\circ$ and $30^\circ$ reverses no conclusive difference, but five change
between conclusive and inconclusive, among them the 27B's main-set lead over Gs, which is inconclusive at both
tolerances and in mean axis error: geometry with priors comes close.

\subsection{Placement and the Corrective Reading}
\label{sec:placement}

\begin{table}[t]
\centering
\caption{Upright placement success (\%, the six upright classes weighted equally; Sec.~\ref{sec:setup}), after one reading (1) or with the corrective reading if needed (2; Sec.~\ref{sec:procedure}). Placeable states: those the true axis places upright. Readers as in Table~\ref{tab:reading}; world- and gripper-aligned refer to the second view; projected axis: the reconstruction reader's axis projected onto the gripper plane. $^{\dagger}$True mesh and pose replace the reconstruction's estimates before the VLM's selection. Bold: the maximum in the column and group, ground-truth rows and $^{\dagger}$ excluded; --: not evaluated.}
\label{tab:placement}
\footnotesize
\setlength{\tabcolsep}{2.2pt}
\begin{tabular}{l cc cc cc cc}
\toprule
 & \multicolumn{4}{c}{Placeable states} & \multicolumn{4}{c}{All states} \\
\cmidrule(lr){2-5}\cmidrule(lr){6-9}
 & \multicolumn{2}{c}{Main} & \multicolumn{2}{c}{Category} & \multicolumn{2}{c}{Main} & \multicolumn{2}{c}{Category} \\
\cmidrule(lr){2-3}\cmidrule(lr){4-5}\cmidrule(lr){6-7}\cmidrule(lr){8-9}
System & 1 & 2 & 1 & 2 & 1 & 2 & 1 & 2 \\
\midrule
\multicolumn{9}{l}{\textit{Up end given}} \\
No reorientation & 9 & -- & 5 & -- & 9 & -- & 5 & -- \\
Orient Anything V2 & 38 & -- & -- & -- & 37 & -- & -- & -- \\
Untuned 27B & 75 & 83 & 72 & 76 & 74 & 81 & 72 & 76 \\
gpt-6-astra & 84 & -- & 76 & -- & 82 & -- & 76 & -- \\
Gms: SAM 3 mask, no priors & 76 & -- & 74 & -- & 73 & -- & 73 & -- \\
Gs: SAM 3 mask, shape priors & 87 & 83 & \textbf{87} & 86 & 85 & 80 & \textbf{87} & 85 \\
Reconstruction, 3D axis & 81 & 86 & 74 & 79 & 79 & 84 & 74 & 79 \\
Reconstruction, projected axis & 87 & 85 & 81 & 80 & 85 & 83 & 81 & 79 \\
Fine-tuned 27B, world-aligned & \textbf{89} & \textbf{94} & 85 & \textbf{93} & \textbf{86} & \textbf{91} & 84 & \textbf{92} \\
Fine-tuned 27B, gripper-aligned & \textbf{89} & 91 & 85 & 89 & \textbf{86} & 88 & 84 & 88 \\
Reconstruction$^{\dagger}$ & 95 & -- & 93 & -- & 92 & -- & 92 & -- \\
Ground-truth axis & 100 & -- & 100 & -- & 97 & -- & 99 & -- \\
\midrule
\multicolumn{9}{l}{\textit{Up end not given}} \\
Fine-tuned 27B, own point order & \textbf{74} & \textbf{80} & \textbf{68} & \textbf{75} & \textbf{72} & \textbf{77} & \textbf{67} & \textbf{75} \\
Fine-tuned 27B, arm-side end up & 43 & -- & 41 & -- & 41 & -- & 41 & -- \\
Gs, arm-side end up & 45 & 42 & 44 & 44 & 43 & 41 & 44 & 43 \\
Ground-truth axis, arm-side end up & 51 & -- & 52 & -- & 49 & -- & 51 & -- \\
\bottomrule
\end{tabular}
\vspace{3pt}
\end{table}

\begin{figure}[t]
  \centering
  \includegraphics[width=\columnwidth]{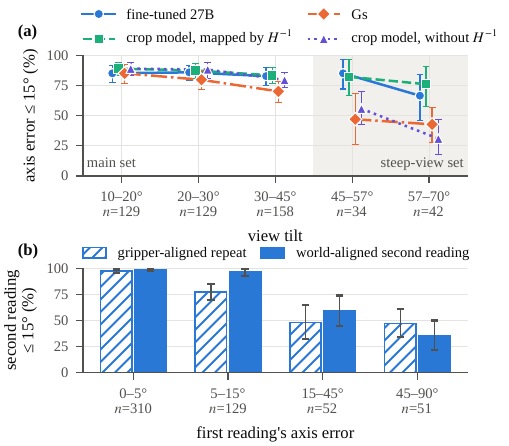}
  \caption{Reading against view tilt (a) and the second reading against the first (b). (a) Share of states with axis
  error $\le 15^\circ$ by view tilt, main set (10--45$^\circ$) and steep-view set (45--70$^\circ$): the fine-tuned 27B on
  the gripper-plane view; a model fine-tuned the same way on a crop of the head-camera image, its answers
  mapped into the view by $H^{-1}$ or read without it (crop model); and Gs (SAM 3 mask, principal axis, shape priors).
  (b) The fine-tuned 27B's second reading on the six upright classes, pooled over \nSecondVfour{} main-set and \nSecondNew{}
  category-set states scored by axis with both second readings, binned by the first reading's error: a gripper-aligned repeat, framed on the gripper as before,
  or a world-aligned second reading, turned so image up is world up; both after the same end-effector turn. Both panels:
  shares of states, not balanced over classes; whiskers: 95\% bootstrap CIs resampling objects; $n$:~states per bin.}
  \label{fig:scope}
\end{figure}

\Cref{tab:placement} gives placement on the six upright classes. A corrective reading raises the fine-tuned 27B
conclusively on both sets, to \placeClosedVfour\% and \placeClosedNew\% of the placeable states, which the true axis
places by construction. After one reading Gs and the 27B differ inconclusively, but a corrective reading lowers Gs's
placement on the main set, so after correction the 27B places conclusively more on both sets; after one reading it
also places conclusively more than gpt-6-astra on both sets and Orient~Anything~V2 on the main set.

The world-aligned second reading is within $15^\circ$ \dSecondWorldVfourPt{} points more often than the first on both
sets, conclusively, and conclusively more often than a gripper-aligned repeat after the same end-effector turn, which
brings no clear gain over the first. \Cref{fig:scope}b breaks this down by the first reading's error: the world-aligned
view helps most after a first error of $5$--$45^\circ$, and in the few states beyond $45^\circ$ the repeat recovers
more. In placement (\cref{tab:placement}) the world-aligned view adds a few points over the gripper-aligned repeat,
conclusively only on the category set.
The fine-tuned 27B answers in a median of 1.86~s per reading on an NVIDIA H800 GPU, rectification and image
encoding included, with one request at a time, so the corrective reading costs one more such answer besides the
end-effector turn.

\textbf{Without the up end.} Of the five formats as asked here, only pointing gives the up end (\cref{sec:answer}).
When none is given, the fine-tuned 27B takes it from its own point order and, after the corrective reading, places
\dPlaceOwnTrueVfourPt{} and \dPlaceOwnTrueNewPt{} points fewer of the placeable states than with the given up end
(\cref{tab:placement}).
The reconstruction reader takes its up end from the selected candidate and places 69\% and 56\% after one corrective
reading, conclusively fewer than the 27B with its own point order. Geometry has no point order; with a kinematic rule,
taking the end toward the arm as up, Gs places fewer than half of the states and even the true axis only about half,
because many objects are grasped from the side, where the rule cannot tell the ends apart. The point order thus
carries information geometry lacks, but the up end remains an input condition of the main results.

\textbf{Other classes.} Tools are placed flat by almost every reader, and every reader with a tool score in
\cref{tab:reading} but Orient~Anything~V2 reads them almost perfectly. Where the up axis faces the camera, geometry
cannot give that answer; the fine-tuned 27B gives it in \faceOursVfour{} such main-set states.
An exploratory breakdown of the reading finds most dish misses on plates held at an angle: with the true axis 15--45$^\circ$ from the closing
axis, the fine-tuned 27B reads 3 of 16 main-set and 1 of 12 category-set dish states within $15^\circ$, against 13 and
12 for Gs and none for the untuned 27B, and almost all misses of the two 27Bs read the plate as not leaning or as leaning the other way. These states span four and three plates, confounding angle and object.

\subsection{Reconstruction as a Control}
\label{sec:reconstruction}

The reconstruction reader asks whether the axis should be estimated in 3D instead of read in the plane. Projected onto
the view, its reading accuracy on the six upright classes differs inconclusively from the fine-tuned 27B's. In 3D, however, it
leaves the gripper plane by a median of \oopLGMedianVfour$^\circ$ and \oopLGMedianNew$^\circ$, whereas the true up axis
stays within \oopTrueNinetyVfour$^\circ$ and \oopTrueNinetyNew$^\circ$ of it (90th percentile, \cref{sec:problem}): what
the plane supplies for free, the reconstruction must estimate from one view. Scored as 3D axes, with the 27B's line
lifted into 3D through $\xg$ and $\zg$, it trails the 27B by \dThreeDLGVfourPt{} and \dThreeDLGNewPt{} points.

In placement both get up to two readings and the same execution and differ only in the turn before the second reading
($90^\circ$ about the vertical for the reconstruction reader, the smallest turn toward a $30^\circ$ view tilt for the
VLM, \cref{sec:procedure}); after the corrective reading the 27B places conclusively more on both sets
(\cref{tab:placement}). Projecting the reconstruction reader's axis onto the plane before placing helps it
conclusively after one reading, after which it differs inconclusively from the 27B, but makes no measurable difference
after the corrective reading, when its axis already lies a median of \oopLGClosedMedianVfour$^\circ$ and
\oopLGClosedMedianNew$^\circ$ out of the plane; with the projection, the 27B still leads by
\dPlaceLGProjClosedVfourPt{} and \dPlaceLGProjClosedNewPt{} points after correction, conclusively.
Selecting the candidate nearest the true axis would let the reconstruction reader place 89\% and 86\% after one
reading, and the true mesh and pose more still (\cref{tab:placement}): both the single-view reconstruction and the
selection cost it. Part of the gap to the 27B may lie in that selection, where the prompt is ours and the selecting VLM
is not fine-tuned on grasps.

\subsection{The View and Its Tilt}
\label{sec:scope}

Reading a head-camera crop instead of the view makes no clear difference: a model fine-tuned the same way on a
head-camera crop, its answers mapped into the view by $\mH^{-1}$, differs inconclusively from the view-trained model on
the main and steep-view sets, whereas omitting the mapping costs \dHomographyStressPt{} points on the steep-view set.
Turning the image answer into an angle in the grasp thus matters; rectifying the image for the reader shows no clear
benefit. Across view tilt (\cref{fig:scope}a), the fine-tuned 27B holds its accuracy up to $57^\circ$ and drops in the
steepest bin, the crop model with mapped answers declines gradually, Gs declines steadily, and the crop model without
the mapping falls furthest.

\section{Conclusion}
\label{sec:conclusion}

Under an approximately planar grasp, kinematics reduce a grasped object's up axis to a line in the gripper plane,
which a VLM can point at or paraphrase. Untuned, pointing reads the
axis best in each of seven open VLMs; after the same fine-tuning of Qwen3.8-27B, pointing and stating the angle differ
inconclusively and choosing among lettered lines stays 14 to 17 points behind.
The fine-tuned pointing reader suffices for placement: told which end is up, it places 94\% and 93\% of the six upright
classes' states the true axis places upright after one corrective reading. Against it, mask geometry comes close
only with per-object shape priors and leads on boxes, small models trained on the same data trail by at least 12
points, and a reconstruction reader, which must estimate what the grasp already fixes, places 8.5 and 13.3 points
fewer after correction even with its axis projected onto the plane.

The study concerns the reading and whether its accuracy suffices for placement: the arm is not modelled, so whether it
can reach the rotated hand pose, including the turn about the vertical before the corrective reading, does not enter,
and only rotation is considered, so where to let go is not decided; the object is
lowered until it first touches the table, a contact that force or tactile sensing could detect. The reading rests on an approximately
planar grasp; the fine-tuned comparison covers only three formats on one model; and the main results give the up end,
without which, from the VLM's own point order, placement is 14 to 18 points lower. Whether a reader fine-tuned on
simulated grasps transfers to a real robot as is or with a little real data remains open, though recent work finds that
policies trained in simulation transfer to real robots, up to zero-shot deployment without real demonstrations of the
task~\cite{jin2026sim2real,inspatio2026r2s2r}. In an exploratory breakdown, the reader
often misjudges which way a plate held at an angle leans, as the untuned model does.\looseness=-1

\bibliographystyle{IEEEtran}
\bibliography{references}
\flushend

\end{document}